\documentclass[sigconf,nonacm]{acmart}
\AtBeginDocument{%
  }

\setcopyright{none}

\renewcommand\footnotetextcopyrightpermission[1]{}

\acmConference[AIAT 2026]
{December, 2026}
{Tokyo, Japan}

\begin{document}

\title{LCRNet: Localized Covariance Representation Learning for EEG Decoding}


\author{Dan Yuan}
\affiliation{%
  \institution{Kyushu University}
  \city{Fukuoka}
  \country{Japan}}
\email{yuan.dan.718@s.kyushu-u.ac.jp}

\author{Haozhe Zhu}
\affiliation{%
  \institution{Kyushu University}
  \city{Fukuoka}
  \country{Japan}}
\email{zhu.haozhe.305@s.kyushu-u.ac.jp}

\author{Yinjie Xie}
\affiliation{%
  \institution{Kyushu University}
  \city{Fukuoka}
  \country{Japan}}
\email{xie.yinjie.786@s.kyushu-u.ac.jp}

\author{Yue Wen}
\affiliation{%
  \institution{Sichuan University of Science \& Engineering}
  \city{Zigong}
  \country{China}}
\email{wenyue@suse.edu.cn}

\author{Shin'ichi Konomi}
\authornote{Corresponding author.}
\affiliation{%
  \institution{Kyushu University}
  \city{Fukuoka}
  \country{Japan}}
\email{konomi.shinichi.848@m.kyushu-u.ac.jp}

\renewcommand{\shortauthors}{Yuan et al.}

\begin{abstract}

Electroencephalography (EEG) decoding remains challenging due to temporal
variability and heterogeneous spatial dependencies. 
Covariance-based methods model EEG signals as symmetric positive definite
(SPD) matrices, enabling the exploitation of second-order statistical
information.
However, existing
SPD-based methods often fail to fully exploit localized covariance
information, limiting the modeling of fine-grained temporal variations and
complex intra-class distributions.
To address this issue, we propose LCRNet, a localized covariance representation learning framework for EEG decoding. LCRNet partitions temporal features into overlapping segments and constructs localized SPD representations using trace-normalized learnable shrinkage covariance estimation. The local representations are then mapped into the Log-Euclidean space, where class-wise prototype learning and reliability-aware aggregation jointly perform geometry-aware classification. Experiments on two public motor imagery (MI) datasets show that LCRNet consistently outperforms representative state-of-the-art methods. The same framework also achieves competitive performance on a steady-state visual evoked potential (SSVEP) dataset, demonstrating its applicability across different EEG decoding paradigms.

\end{abstract}






\maketitle

\section{Introduction}

Electroencephalography (EEG) is a non-invasive brain signal with high temporal resolution and has become one of the most widely used modalities for brain--computer interfaces (BCIs)~\cite{vaid2015eeg}. By decoding neural activity into control commands, EEG-based BCIs have shown great potential in applications such as neurorehabilitation, intelligent prostheses, assistive robotics, and human--computer interaction~\cite{wolpaw2007brain}.
Among different EEG paradigms, motor imagery~\cite{pfurtscheller2001motor} (MI), in which users actively generate motor intentions by imagining movements such as left-hand, right-hand, foot, or tongue movements without physically executing them, and steady-state visual evoked potential~\cite{vialatte2010steady} (SSVEP), in which users focus on visual stimuli flickering at different frequencies to evoke frequency-specific brain responses, are two of the most extensively studied paradigms. They represent asynchronous and synchronous neural responses, respectively.
Although deep learning has substantially improved EEG decoding performance~\cite{roy2019deep}, learning robust representations from highly non-stationary and heterogeneous EEG signals remains challenging~\cite{lotte2018review}.


Existing EEG decoding methods can be broadly categorized into three groups. The first group learns feature representations directly in the Euclidean space using convolutional neural networks (CNNs) and attention-based architectures~\cite{lawhern2018eegnet, zhao2024ctnet, altaheri2022physics}. These methods have achieved remarkable progress by learning spatial and temporal patterns from EEG signals, but they usually overlook the intrinsic geometric relationships among EEG channels.
The second group represents EEG signals using symmetric positive definite (SPD) covariance matrices and performs learning on Riemannian manifolds~\cite{congedo2017riemannian}. Covariance matrices characterize the pairwise covariance among EEG channels, capturing second-order statistical dependencies and spatial interactions between electrodes. This representation provides a compact description of the underlying spatial structure of EEG signals while preserving their intrinsic geometry. Since SPD matrices lie on a non-Euclidean manifold, directly applying conventional Euclidean operations may distort their geometric structure. Consequently, Riemannian geometry~\cite{barachant2011multiclass} has been introduced to enable geometry-preserving analysis of covariance representations. 
Representative methods include the Minimum Distance to Riemannian Mean~\cite{barachant2011multiclass} (MDRM), which classifies covariance matrices using Riemannian distances, and tangent-space learning approaches~\cite{barachant2013classification}, which map SPD matrices to a Euclidean tangent space for conventional machine learning algorithms. By explicitly modeling channel-wise covariance structures, these methods often provide improved robustness and interpretability over conventional Euclidean approaches.
Recently, a third line of research has attempted to combine deep neural networks with Riemannian geometry~\cite{pan2022matt, wang2026towards}. These methods typically employ convolutional neural networks to extract spatial--temporal EEG features, followed by SPD covariance representations that are learned on Riemannian manifolds to capture complex channel-wise covariance structures and temporal dependencies. By combining the representation capability of deep networks with geometry-aware covariance learning, these hybrid approaches have demonstrated promising performance on a variety of EEG decoding tasks.

Despite these advances, two limitations remain. First, existing geometry-aware methods mainly focus on improving covariance estimation or manifold learning~\cite{huang2017riemannian, paillard2025green}. Local covariance representations are typically processed independently, making it difficult to jointly optimize multiple local covariance patterns and fully exploit their complementary geometric information. Second, most existing methods~\cite{liang2025secnet, huang2025deep} are developed for a specific EEG paradigm and often rely on task-dependent model designs, making it difficult to apply the same framework across different EEG decoding tasks. These limitations motivate a unified geometry-aware framework that jointly models localized covariance representations while remaining applicable to different EEG paradigms.

To address these challenges, we propose \textbf{LCRNet}, a \textbf{L}ocalized \textbf{C}ovariance \textbf{R}epresentation learning framework for EEG decoding. Instead of processing local covariance representations independently, LCRNet jointly models multiple overlapping local SPD representations to capture complementary temporal covariance patterns. The localized SPD representations are mapped into the Log-Euclidean space, where geometry-aware class modeling is performed through multiple learnable prototypes. A reliability-aware aggregation strategy then integrates the local geometric evidence into a trial-level prediction. LCRNet is built upon a unified covariance representation rather than paradigm-specific model designs, the same framework can be directly applied to both MI and SSVEP decoding.

The main contributions of this work are summarized as follows:

\begin{itemize}

\item We propose LCRNet, a localized covariance representation learning framework that jointly models multiple overlapping SPD representations, enabling fine-grained characterization of temporal covariance patterns while preserving the intrinsic geometry of the SPD manifold.

\item We develop a geometry-aware class modeling strategy that combines Log-Euclidean prototype learning with reliability-aware aggregation, providing a flexible representation for heterogeneous covariance distributions.

\item We evaluate LCRNet on two public MI datasets and one public SSVEP dataset. Experimental results demonstrate that the proposed framework achieves competitive performance across different EEG paradigms using a unified architecture.
    
\end{itemize}

\section{Method}

\subsection{Overview of the Proposed Framework}

\begin{figure*}[t]
    \centering
    \includegraphics[width=\textwidth]{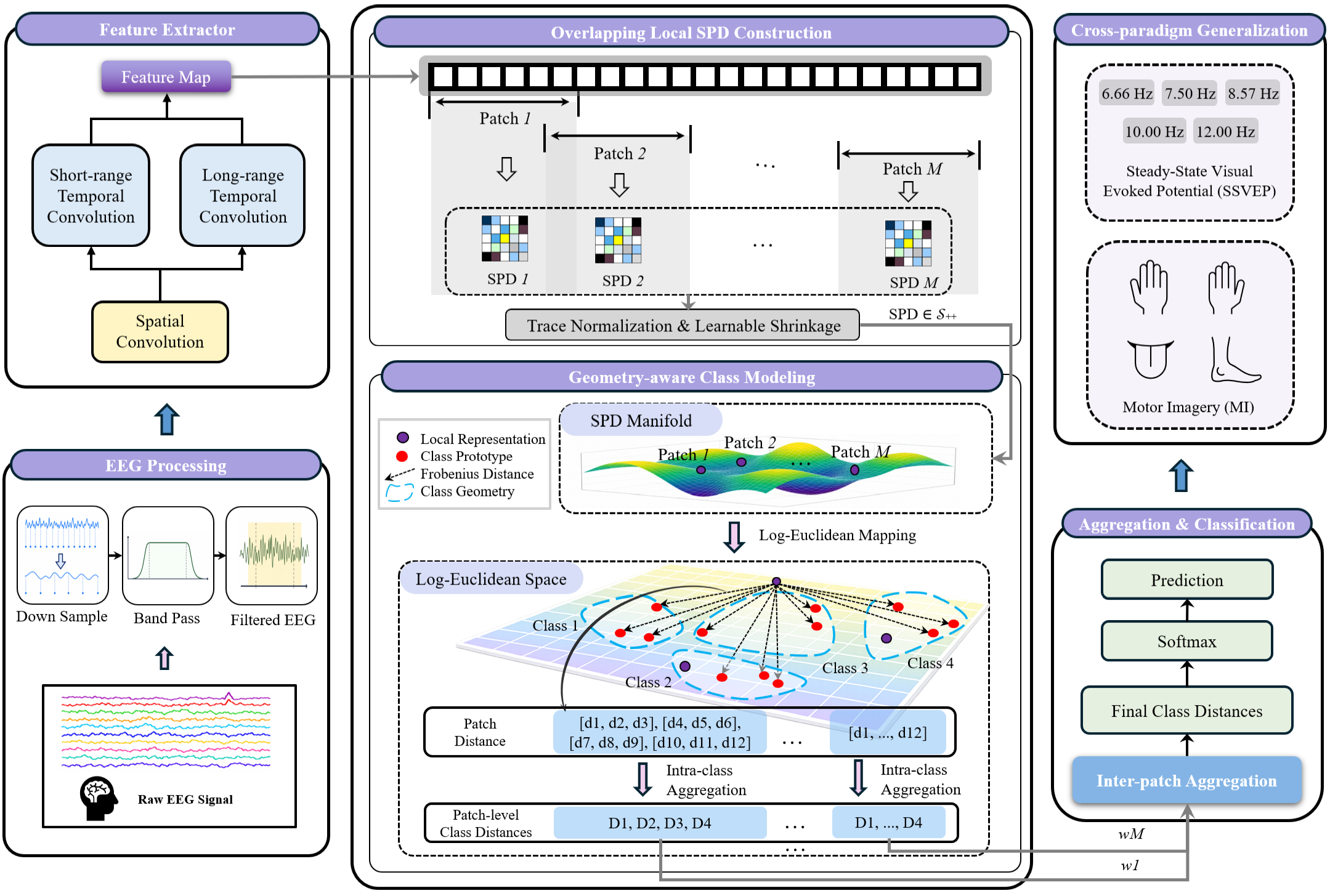}
    \caption{
Overview of the proposed LCRNet. Raw EEG signals are first preprocessed and then transformed into spatial--temporal feature maps by a  feature extractor. The resulting features are then processed through three geometry-aware stages: (1) \emph{Overlapping Local SPD Construction}, where the feature map is partitioned into overlapping temporal patches and converted into localized SPD representations using trace-normalized learnable shrinkage covariance estimation; (2) \emph{Geometry-aware Class Modeling}, where the local SPD representations are mapped into the Log-Euclidean space and matched to class-wise prototypes using squared Frobenius distance, followed by intra-class and inter-patch aggregation; and (3) \emph{Aggregation \& Classification}, where the aggregated class distances are converted into the final prediction. The same framework is directly applicable to both MI and SSVEP decoding. For illustration, the geometry-aware class modeling module is shown using four classes with three prototypes per class.
}
    \label{fig:framework}
\end{figure*}

The overall architecture of the proposed LCRNet is illustrated in Fig.~\ref{fig:framework}. Given a preprocessed EEG trial, LCRNet first extracts spatial--temporal features using a lightweight convolutional feature extractor. The resulting feature map is then divided into multiple overlapping temporal patches, where each patch corresponds to a local temporal segment of the feature sequence. Each patch is transformed into an SPD representation through trace-normalized learnable shrinkage covariance estimation. The resulting SPD representations are subsequently mapped into the Log-Euclidean space, where class-wise prototype learning models the geometric distribution of each category. 
Finally, the patch-level class distances are fused through reliability-aware aggregation to produce the final prediction. Since all subsequent processing is performed on localized covariance representations, the proposed framework provides a unified representation learning pipeline that can be readily applied to different EEG decoding paradigms.

Given a preprocessed EEG trial
$\mathbf{X}\in\mathbb{R}^{C\times T}$,
the feature extractor produces a spatial--temporal feature map
$\mathbf{F}$,
which is partitioned into $M$ overlapping temporal patches
$\{\mathbf{F}_i\}_{i=1}^{M}$.
Each patch is converted into a localized SPD representation
$\mathbf{P}_i\in\mathcal{S}_{++}^{D}$,
which is subsequently mapped into the Log-Euclidean space as
$\mathbf{L}_i$.
For each class, $K$ learnable prototypes
$\{\mathbf{Q}_{c,k}\}_{k=1}^{K}$
are maintained in the Log-Euclidean space.
The patch-level distances between $\mathbf{L}_i$ and the class prototypes are first aggregated within each class and then fused across temporal patches through reliability-aware aggregation to produce the final prediction.
The following subsections describe each stage of the proposed framework in detail.

\subsection{Feature Extractor}

The feature extractor is inspired by~\cite{wei2019spatial}, aiming to transform input EEG signals into compact spatial--temporal representations while preserving the temporal dynamics required for subsequent covariance modeling. As illustrated in Fig.~\ref{fig:framework}, the extractor consists of a spatial convolution followed by a dual-scale temporal convolution module.

Given an input EEG trial
$\mathbf{X}\in\mathbb{R}^{C\times T}$,
the feature extractor first applies a spatial convolution to project the EEG signals into a latent feature space, followed by a dual-scale temporal convolution to capture both short- and long-range temporal dependencies. The resulting feature map is given by
\begin{equation}
\mathbf{F}
=
\phi_{\mathrm{short}}\!\left(\phi_s(\mathbf{X})\right)
+
\alpha\,
\phi_{\mathrm{long}}\!\left(\phi_s(\mathbf{X})\right),
\end{equation}
where $\phi_s(\cdot)$ denotes the spatial convolution operator, $\phi_{\mathrm{short}}(\cdot)$ and $\phi_{\mathrm{long}}(\cdot)$ denote the short- and long-range temporal convolution operators, respectively, and $\alpha\in[0,\alpha_{\max}]$ is a learnable residual coefficient constrained by a sigmoid parameterization. The resulting feature map $\mathbf{F}\in\mathbb{R}^{D\times T}$ is subsequently used for localized covariance representation learning.

\subsection{Overlapping Local SPD Construction}

Existing covariance-based methods usually construct local covariance representations and process them independently or aggregate them using simple pooling strategies~\cite{gao2022convolutional}, making it difficult to explicitly characterize localized covariance representations and complex intra-class distributions.
To address this limitation, LCRNet jointly learns localized covariance representations and geometry-aware prototype modeling, enabling fine-grained characterization of local covariance structures and adaptive integration across overlapping temporal patches.

The extracted feature map
$\mathbf{F}\in\mathbb{R}^{D\times T}$
is partitioned along the temporal dimension into $M$ overlapping local patches,
\begin{equation}
\left\{\mathbf{F}_i\right\}_{i=1}^{M},
\qquad
\mathbf{F}_i\in\mathbb{R}^{D\times W},
\end{equation}
where $W$ denotes the temporal length of each patch. 
The adopted construction allows neighboring patches to share partial temporal observations through a fixed overlap ratio. This shared temporal support reduces the abrupt separation introduced at patch boundaries and enables adjacent representations to describe locally continuous covariance structures.

Each patch is then represented by a covariance matrix that characterizes the second-order dependencies among latent feature dimensions within the temporal neighborhood. To isolate local covariance estimation from patch-specific mean activation levels, the temporal mean of each feature dimension is removed before covariance estimation,
\begin{equation}
\mathbf{C}_i
=
\frac{1}{W-1}
\bar{\mathbf{F}}_i
\bar{\mathbf{F}}_i^{\top},
\end{equation}
where
\(
\bar{\mathbf{F}}_i
=
\mathbf{F}_i
-
\boldsymbol{\mu}_i\mathbf{1}_{W}^{\top}
\)
and
\(
\boldsymbol{\mu}_i
=
\frac{1}{W}\mathbf{F}_i\mathbf{1}_{W}
\)
denotes the temporal mean vector of the $i$th patch.
The resulting covariance sequence characterizes how the statistical dependency structure changes across partially shared temporal neighborhoods, providing a finer description of local EEG dynamics than independently constructed non-overlapping patches.

Since local patches may differ in signal magnitude, trace normalization is applied to suppress patch-wise scale variations,
\begin{equation}
\widetilde{\mathbf{C}}_i
=
\frac{\mathbf{C}_i}
{\operatorname{tr}(\mathbf{C}_i)}.
\end{equation}
This normalization retains the relative covariance structure within each patch while placing the local representations on a comparable scale.
The normalized covariance matrix is subsequently regularized using a learnable shrinkage estimator,
\begin{equation}
\mathbf{P}_i
=
(1-\lambda)\widetilde{\mathbf{C}}_i
+
\lambda
\frac{\mathbf{I}}{D},
\end{equation}
where
\(
\lambda\in[\lambda_{\min},\lambda_{\max}]
\)
is a learnable shrinkage coefficient and
\(
\mathbf{I}
\)
is the identity matrix. The shrinkage term adaptively balances the sample covariance with an isotropic reference, reducing estimation instability caused by the limited number of temporal observations within each local patch. A small diagonal regularization term
\(
\varepsilon\mathbf{I}
\)
is finally added to guarantee strict positive definiteness, yielding
\(
\mathbf{P}_i\in\mathcal{S}_{++}^{D}.
\)

The overlapping construction therefore produces a sequence of localized SPD representations with partially shared temporal support. Rather than treating covariance matrices from disjoint temporal segments as independent representations, it preserves the continuity of covariance information across neighboring patches and provides denser coverage of local temporal dynamics. The resulting set
\(
\{\mathbf{P}_i\}_{i=1}^{M}
\)
forms the geometric input to the subsequent geometry-aware class modeling.

\subsection{Geometry-aware Class Modeling}

The localized SPD representations preserve temporal covariance structures, but they lie on the nonlinear manifold $\mathcal{S}_{++}^{D}$ and therefore are not directly compatible with conventional Euclidean prototype matching. LCRNet addresses this issue by mapping each local SPD matrix into the Log-Euclidean space~\cite{arsigny2007geometric}, where class-wise prototypes and distance-based classification can be learned jointly with the feature extractor. The resulting classifier consists of three successive operations: Log-Euclidean mapping, intra-class prototype aggregation, and reliability-weighted inter-patch aggregation.

To enable Euclidean learning,
each localized SPD representation
$\mathbf{P}_i\in\mathcal{S}_{++}^{D}$
is mapped into the Log-Euclidean space through matrix logarithm.
Specifically, let
\begin{equation}
\mathbf{P}_i
=
\mathbf{U}_i
\boldsymbol{\Lambda}_i
\mathbf{U}_i^{\top},
\end{equation}
where $\mathbf{U}_i$ contains the eigenvectors and
$\boldsymbol{\Lambda}_i$ is the diagonal matrix of eigenvalues. The corresponding Log-Euclidean representation is obtained as
\begin{equation}
\mathbf{L}_i
=
\log(\mathbf{P}_i)
=
\mathbf{U}_i
\log(\boldsymbol{\Lambda}_i)
\mathbf{U}_i^{\top},
\qquad
\mathbf{L}_i\in\operatorname{Sym}(D),
\label{eq:log_mapping}
\end{equation}
where $\operatorname{Sym}(D)$ denotes the vector space of $D\times D$ symmetric matrices. For numerical stability, the eigenvalues are lower-bounded by a small positive constant before applying the logarithm to improve numerical stability. Once mapped into this space, the local representations can be compared using standard matrix-space operations without projecting them back onto the SPD manifold.

To account for the substantial intra-class variability of EEG signals, each class is represented by multiple learnable prototypes rather than a single class center. Let $N$ denote the number of classes and let each class contain $K$ prototypes. The prototype set associated with class $c$ is defined as
\begin{equation}
\mathcal{Q}_{c}
=
\left\{
\mathbf{Q}_{c,1},
\mathbf{Q}_{c,2},
\ldots,
\mathbf{Q}_{c,K}
\right\},
\qquad
\mathbf{Q}_{c,k}\in\operatorname{Sym}(D),
\label{eq:prototype_set}
\end{equation}
where all prototypes are initialized as trainable symmetric matrices and jointly optimized with the entire network. The prototypes are optimized directly in the Log-Euclidean space and therefore are not required to satisfy an SPD constraint. 
For the $i$th localized representation, the distance to the $k$th prototype of class $c$ is computed as
\begin{equation}
\begin{split}
d_{i,c,k}
&=
\left\|
\mathbf{L}_i-\mathbf{Q}_{c,k}
\right\|_F^2 \\
&=
\operatorname{tr}
\!\left[
(\mathbf{L}_i-\mathbf{Q}_{c,k})^\top
(\mathbf{L}_i-\mathbf{Q}_{c,k})
\right],
\end{split}
\label{eq:prototype_distance}
\end{equation}
where $c=1,\ldots,N$ and $k=1,\ldots,K$ denote the class and prototype indices, respectively.
This operation evaluates the distances from each localized representation to all $NK$ learnable prototypes.
The distances belonging to the same class are then aggregated using a nearest-prototype operator,
\begin{equation}
D_{i,c}
=
\min_{k\in\{1,\ldots,K\}}
d_{i,c,k},
\label{eq:intra_class_aggregation}
\end{equation}
where $D_{i,c}$ denotes the patch-level distance between the $i$th localized representation and class $c$. 
This intra-class aggregation allows different prototypes to capture distinct localized covariance structures within the same EEG category while relaxing the restrictive single-center assumption.

Different temporal patches do not necessarily contribute equally to trial-level classification. LCRNet therefore learns a class-independent importance score for each local representation. Let
\(
\operatorname{vec}(\mathbf{L}_i)\in\mathbb{R}^{D^{2}}
\)
denote the vectorized Log-Euclidean representation. Its patch score is computed by a multilayer perceptron,
\begin{equation}
a_i
=
g\!\left(
\operatorname{vec}(\mathbf{L}_i)
\right),
\label{eq:patch_score}
\end{equation}
where $g(\cdot)$ consists of two fully connected layers with a GELU activation and dropout between them. The scores are normalized across all $M$ patches using the softmax function,
\begin{equation}
w_i
=
\frac{\exp(a_i)}
{\sum_{j=1}^{M}\exp(a_j)},
\qquad
\sum_{i=1}^{M}w_i=1.
\label{eq:patch_weight}
\end{equation}
The final distance to class $c$ is then obtained through reliability-weighted inter-patch aggregation,
\begin{equation}
D_c
=
\sum_{i=1}^{M}
w_i D_{i,c}.
\label{eq:inter_patch_aggregation}
\end{equation}
Because the same weight $w_i$ is applied to the distances of all classes, it reflects the overall importance of a temporal patch rather than a class-specific confidence score.

Finally, the aggregated class distances are converted into classification logits,
\begin{equation}
z_c
=
-
\left(
\exp(\eta)+\varepsilon_{\tau}
\right)
D_c
+
b_c,
\label{eq:classification_logit}
\end{equation}
where $b_c$ is a learnable class bias, $\eta$ is a learnable scaling parameter optimized during training, and $\varepsilon_{\tau}$ is a small positive constant ensuring a strictly positive distance scale.
The posterior probability and the predicted label are then obtained as
\begin{equation}
p(y=c\mid\mathbf{X})
=
\frac{\exp(z_c)}
{\sum_{r=1}^{N}\exp(z_r)},
\qquad
\hat{y}
=
\arg\max_{c}
p(y=c\mid\mathbf{X}),
\label{eq:prediction}
\end{equation}

The resulting hierarchical distance aggregation combines the evidence from multiple localized covariance representations to produce the final prediction for each EEG trial, completing the proposed geometry-aware classification framework.

\section{Experiments}

\subsection{Datasets and Evaluation Protocol}

We evaluated the proposed LCRNet on three public EEG datasets covering two representative BCI paradigms: MI and SSVEP. BCIC-IV-2a and OpenBMI were adopted for MI decoding, while MAMEM-SSVEP-II was used to evaluate the applicability of the proposed framework to the SSVEP paradigm. The main statistics of the three datasets are summarized in Table~\ref{tab:datasets}.

\begin{table}[t]
\centering
\caption{Statistics of the EEG datasets used in this study.}
\label{tab:datasets}
\renewcommand{\arraystretch}{1.15}
\resizebox{\columnwidth}{!}{
\begin{tabular}{lccccc}
\toprule
\textbf{Dataset} &
\textbf{Paradigm} &
\textbf{Subjects} &
\textbf{Classes} &
\textbf{Channels} &
\textbf{Original Rate} \\
\midrule
BCIC-IV-2a     & MI    & 9  & 4 & 22 & 250 Hz  \\
OpenBMI        & MI    & 54 & 2 & 20 & 1000 Hz \\
MAMEM-SSVEP-II & SSVEP & 11 & 5 & 8  & 250 Hz  \\
\bottomrule
\end{tabular}
}
\end{table}

\textbf{BCIC-IV-2a.}
BCIC-IV-2a~\cite{tangermann2012review} is a four-class MI benchmark dataset. Following the commonly adopted preprocessing protocol, the EEG signals were down-sampled to 128 Hz, band-pass filtered between 4 and 38 Hz, and segmented from 0.5 s to 4 s after cue onset, resulting in 438 temporal samples per trial. The first recording session was used for training and the second for testing.

\textbf{OpenBMI.}
OpenBMI~\cite{lee2019eeg} is a binary MI dataset. Following the official protocol, 20 channels over the motor cortex were retained. The EEG signals were down-sampled to 250 Hz, band-pass filtered between 0.5 and 100 Hz, and further denoised using a 60-Hz notch filter. The first session of each subject was used for training and the second session for testing.

\textbf{MAMEM-SSVEP-II.}
MAMEM-SSVEP-II~\cite{oikonomou2016comparative} is a five-class SSVEP dataset with stimulation frequencies of 6.66, 7.50, 8.57, 10.00, and 12.00 Hz. The EEG signals were band-pass filtered between 1 and 50 Hz, and eight occipital channels (PO7, PO3, POz, PO4, PO8, O1, Oz, and O2) were selected. Following the preprocessing protocol adopted in previous work, each trial was divided into four non-overlapping 1-s epochs from 1 s to 5 s after stimulus onset, resulting in input samples of size $8\times125$. Sessions 1--3 were used for training, session 4 for validation, and session 5 for testing.

\textbf{Evaluation Protocol.}
All experiments followed a subject-dependent cross-session evaluation protocol. Classification accuracy (\%) was adopted as the primary evaluation metric, and the reported mean and standard deviation were calculated across subjects. Unless otherwise specified, all reproduced methods were evaluated using the same data splits and preprocessing settings. The proposed framework was implemented in Python 3.8 using PyTorch 1.10.2.

\subsection{Comparison with State-of-the-Art Methods}

We compare LCRNet with representative EEG decoding methods, including conventional spatial filtering approaches, CNN-based models, Transformer-based architectures, and recent geometry-aware methods. Tables~\ref{tab:mi_results} and~\ref{tab:ssvep_results} summarize the results on two MI datasets and one SSVEP dataset. Per-subject classification accuracies on all three datasets are provided in Appendix~\ref{Appendix}.

\begin{table}[t]
	\centering
	\caption{Comparison with representative state-of-the-art methods on the two MI datasets (\%).}
	\label{tab:mi_results}
	\renewcommand{\arraystretch}{1.15}
	\begin{tabular}{lcccc}
		\toprule
		\textbf{Methods} &
		\multicolumn{2}{c}{\textbf{BCIC-IV-2a}} &
		\multicolumn{2}{c}{\textbf{OpenBMI}} \\
		\cmidrule(lr){2-3}
		\cmidrule(lr){4-5}
		& Acc & Std & Acc & Std \\
		\midrule
		EEGNet \cite{lawhern2018eegnet}      		 & 73.15 & 9.29  & 63.63 & 11.08 \\
		FBCSP-SVM \cite{ang2008filter}      & 66.13 & 16.11 & 64.66 & 17.80 \\
		Conformer \cite{song2022eeg}      & 73.92 & 14.04 & 68.22 & 17.27 \\
		Tensor-CSPNet \cite{ju2022tensor}  & 71.95 & 13.36 & 69.50 & 15.15 \\
		Graph-CSPNet \cite{ju2023graph}   & 73.61 & 13.97 & 69.69 & 14.72 \\
		MAtt \cite{pan2022matt}           & 72.57 & 12.82 & 69.84 & 15.10 \\
		MIFM \cite{li2025manifold}           & 74.55 & 8.55 & -- & -- \\
		\midrule
		\textbf{LCRNet (Ours)} &
		\textbf{76.43} & 13.39 &
		\textbf{70.35} & 16.62 \\
		\bottomrule
	\end{tabular}
\end{table}

\begin{table}[t]
	\centering
	\caption{Comparison with representative state-of-the-art methods on the MAMEM-SSVEP-II dataset (\%).}
	\label{tab:ssvep_results}
	\renewcommand{\arraystretch}{1.15}
	\begin{tabular}{lcc}
		\toprule
		\textbf{Methods} & \textbf{Acc} & \textbf{Std} \\
		\midrule
		Conformer \cite{song2022eeg}      & 60.65 & 25.56 \\
		Trans \cite{xie2022transformer}          & 59.12 & 24.60 \\
		SGLNet \cite{gong2023spiking}         & 27.51 & 6.65 \\
		DeepSleepNet \cite{eldele2023self}   & 37.57 & 13.43 \\
		CS-CNN \cite{hu2023cross}         & 34.47 & 11.47 \\
		EEG-Inception \cite{barmpas2023improving}  & 57.63 & 26.08 \\
		TA-MFFNet \cite{peng2023ta}      & 31.75 & 14.80 \\
		\midrule
		\textbf{LCRNet (Ours)} & \textbf{67.00} & 26.18 \\
		\bottomrule
	\end{tabular}
\end{table}

On the BCIC-IV-2a dataset, LCRNet achieves the highest average accuracy
of 76.43\%, improving upon MIFM by 1.88 percentage points. This gain
indicates that jointly modeling multiple localized covariance representations
can improve the average decoding performance over existing Euclidean and
geometry-aware approaches. The standard deviation of 13.39\%, however,
shows that the improvement in average accuracy is accompanied by noticeable
variation across subjects.
On the OpenBMI dataset, LCRNet achieves an average accuracy of 70.35\%,
exceeding MAtt by 0.51 percentage points. Although the improvement is
modest, it is achieved on a substantially larger cohort of 54 subjects,
providing further evidence for the effectiveness of LCRNet under greater
inter-subject heterogeneity.
The standard deviations of the compared methods range from 11.08\% to
17.80\%, with LCRNet yielding 16.62\%, indicating that considerable
inter-subject variability remains on this dataset.

To further evaluate the generality of the proposed framework, experiments
were conducted on the MAMEM-SSVEP-II dataset. As shown in
Table~\ref{tab:ssvep_results}, LCRNet achieves the highest average accuracy
of 67.00\%, exceeding Conformer by 6.35 percentage points. This represents
the largest improvement over the strongest competing method among the three
evaluated datasets, demonstrating that the proposed localized covariance
modeling also transfers effectively to SSVEP decoding. Meanwhile, several
competitive methods on this dataset exhibit standard deviations above 20\%,
including LCRNet at 26.18\%, indicating pronounced subject-dependent
performance differences in SSVEP decoding.

Across the three datasets, LCRNet improves the best competing average
accuracy by 1.88, 0.51, and 6.35 percentage points on BCIC-IV-2a,
OpenBMI, and MAMEM-SSVEP-II, respectively. The improvement is relatively
modest on OpenBMI, while a more pronounced gain is observed on
MAMEM-SSVEP-II, showing that the performance improvement varies across
the evaluated datasets. At the same time, the standard deviations across
subjects indicate that improvements in mean accuracy do not necessarily
translate into reduced inter-subject variability. These results demonstrate
the benefit of LCRNet in improving average decoding performance, while
more stable performance across heterogeneous subjects remains an important
direction for further investigation.

\subsection{Model Complexity Analysis}

To assess the computational cost introduced by localized covariance representation learning and geometry-aware class modeling, LCRNet was compared with several representative EEG decoding methods in terms of the number of trainable parameters, training time, and inference time. The comparison results on BCIC-IV-2a are summarized in Table~\ref{tab:complexity_bci2a}.

LCRNet contains 52.3k trainable parameters, which is considerably smaller than Conformer (441.7k), Tensor-CSPNet (177.5k), and Graph-CSPNet (97.1k), while remaining larger than lightweight models such as MAtt (9.0k). This moderate increase in model size mainly comes from the learnable prototype classifier, whereas the overlapping covariance construction introduces almost no additional trainable parameters.

In terms of computational efficiency, LCRNet requires 0.383 s per training epoch and $2.59\times10^{-3}$ s per sample during inference. Its inference speed is comparable to Conformer, while being substantially faster than Tensor-CSPNet, Graph-CSPNet, and MAtt. These results indicate that introducing localized covariance representations and prototype-based geometric modeling does not noticeably increase the computational cost of EEG decoding.

Taken together with the classification results, LCRNet achieves improved decoding performance while maintaining a relatively low model complexity, making it practical for real-time EEG decoding applications.

\begin{table}[t]
\centering
\caption{Model complexity comparison on BCIC-IV-2a. ``Params'' denotes the number of trainable parameters (k), while ``Training'' and ``Inference'' denote the average training time per epoch (s/epoch) and inference time per sample (s/sample), respectively.}
\label{tab:complexity_bci2a}
\begin{tabular}{lccc}
\toprule
\textbf{Methods} &
\textbf{Params} &
\textbf{Training} &
\textbf{Inference} \\
\midrule
Conformer     & 441.7 & 0.52  & 2.67E-03 \\
Tensor-CSPNet & 177.5 & 3.85  & 8.57E-02 \\
Graph-CSPNet  & 97.1  & 5.39  & 1.16E-01 \\
MAtt          & 9.0   & 1.05  & 2.98E-03 \\
\midrule
\textbf{LCRNet} & \textbf{52.3} & \textbf{0.383} & \textbf{2.59E-03} \\
\bottomrule
\end{tabular}
\end{table}

\subsection{Ablation Study}

\subsubsection{Contribution of Each Component}

To examine the contribution of the main components, we progressively build LCRNet from a simple baseline. The baseline consists of the feature extractor (FE) followed by a linear classifier. We first introduce overlapping local SPD construction (OLSPD) while retaining the original linear classifier. We then replace the linear classifier with a conventional mean-pooling classification head operating on the localized SPD representations. Next, geometry-aware class modeling (GACM) with uniform patch aggregation is introduced. Finally, the reliability-aware aggregation module is incorporated to obtain the full LCRNet. Table~\ref{tab:ablation} reports the results on BCIC-IV-2a.

\begin{table}[t]
\centering
\caption{Ablation study of LCRNet on the BCIC-IV-2a dataset.}
\label{tab:ablation}
\begin{tabular}{lc}
\hline
\textbf{Model Variant} & \textbf{Mean Acc (\%)} \\
\hline
FE + classifier & 27.74 \\
FE + OLSPD + classifier & 49.19 \\
FE + OLSPD + Mean Pooling Head & 58.06 \\
FE + OLSPD + GACM (Uniform Aggregation) & 75.46 \\
Full model (LCRNet) & \textbf{76.43} \\
\hline
\end{tabular}
\end{table}

The baseline achieves an average accuracy of 27.74\%. Introducing OLSPD increases the accuracy to 49.19\%, a gain of 21.45 percentage points. This result shows that covariance representations constructed from overlapping temporal patches retain useful channel-dependency information that is not fully captured by direct classification of the convolutional features. Replacing the linear classifier with a conventional mean-pooling classification head further improves the accuracy to 58.06\%, indicating that localized SPD representations are more discriminative than the convolutional feature representations even without geometry-aware prototype learning.

Adding GACM with uniform aggregation further raises the accuracy to 75.46\%. In this variant, local SPD representations are mapped into the Log-Euclidean space, matched against multiple class-wise prototypes, and averaged uniformly across patches. The substantial improvement over OLSPD with a conventional classifier highlights the effectiveness of geometry-aware prototype learning for modeling intra-class variability.
The full model employs reliability-aware inter-patch aggregation and achieves an average accuracy of 76.43\%, yielding a further improvement of 0.97 percentage points over uniform aggregation. Although the improvement is modest, the result indicates that different temporal patches contribute unequally to the final prediction and can be more effectively integrated through adaptive weighting.

The ablation results assign distinct roles to the three stages: OLSPD constructs localized covariance representations, GACM models class distributions in the Log-Euclidean space, and reliability-aware aggregation accounts for differences in the contribution of individual temporal patches.

\subsubsection{Effectiveness of the Number of Prototypes}

\begin{figure}[t]
    \centering
    \includegraphics[width=0.85\linewidth]{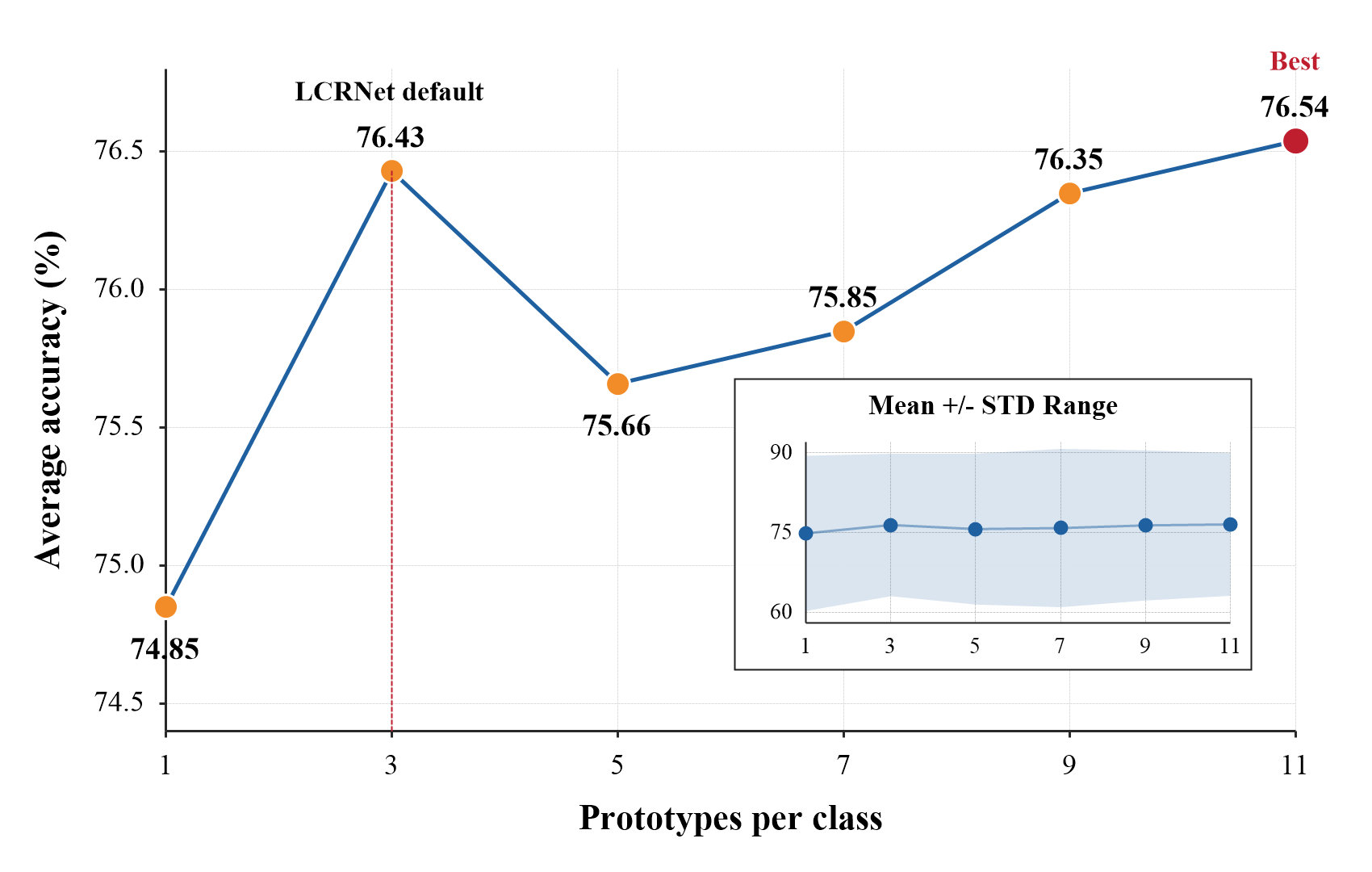}
    \caption{Effect of the number of prototypes per class on classification performance. The main curve shows the average accuracy under different prototype numbers, while the inset presents the corresponding mean $\pm$ standard deviation range across subjects.}
    \label{fig:prototype_number}
\end{figure}

To study the influence of the number of class prototypes, we varied the number of prototypes per class from 1 to 11 while keeping all other settings unchanged. The results are shown in Fig.~\ref{fig:prototype_number}.

Using a single prototype per class achieves an average accuracy of 74.85\%. Increasing the number of prototypes to three improves the accuracy to 76.43\%, showing that multiple prototypes provide a better description of the heterogeneous covariance distributions within each class.

Further increasing the number of prototypes does not consistently improve the performance. Once more than three prototypes are used, the accuracy fluctuates within a narrow range, indicating that a small number of prototypes is sufficient to characterize the geometric distribution of each class.
The standard deviation also remains relatively stable across different prototype numbers, indicating that the model is not particularly sensitive to this hyperparameter. Considering the favorable trade-off between classification accuracy and computational efficiency, three prototypes per class were adopted as the default setting in all subsequent experiments.

\subsubsection{Effect of the Overlap Ratio}

\begin{table}[t]
\centering
\caption{Effect of different overlap ratios on BCIC-IV-2a.}
\label{tab:overlap}
\small
\begin{tabular}{ccc}
\toprule
\textbf{Overlap Ratio} & \textbf{Mean Acc (\%)} & \textbf{Std (\%)}\\
\midrule
0    & 73.88 & 15.53 \\
0.25 & 74.88 & 14.97 \\
\textbf{0.50} & \textbf{76.43} & 13.39 \\
0.75 & 75.93 & \textbf{13.05} \\
\bottomrule
\end{tabular}
\end{table}

To evaluate the effect of overlapping local windows, we varied the
overlap ratio while keeping all other settings unchanged. As shown in
Table~\ref{tab:overlap}, using overlapping windows consistently improves
the decoding performance over the non-overlapping setting. The mean
accuracy increases from 73.88\% to 76.43\% as the overlap ratio increases
from 0 to 0.5, where the best performance is achieved.

A moderate overlap allows neighboring windows to share temporal
information, reducing the chance that informative patterns are separated
by window boundaries. Increasing the overlap ratio beyond 0.5 yields no
further improvement. 
With an overlap ratio of 0.75, the mean accuracy slightly decreases to
75.93\%, suggesting that the additional overlap mainly introduces
redundant local representations. Therefore, the overlap ratio is set to 0.5 by default.

\subsection{Visualization}

\subsubsection{Brain Region Analysis}

To qualitatively analyze the spatial behavior of LCRNet, we visualize the channel-wise relevance learned by the model on the BCIC-IV-2a dataset. For an input trial $\mathbf{X}\in\mathbb{R}^{C\times T}$ and the logit score $f_c(\mathbf{X})$ of class $c$, the relevance of channel $i$ is computed using Grad$\times$Input:
\begin{equation}
a_i(\mathbf{X},c)=
\frac{1}{T}
\sum_{t=1}^{T}
\left|
X_{i,t}
\frac{\partial f_c(\mathbf{X})}{\partial X_{i,t}}
\right|.
\end{equation}
The channel relevance scores are first averaged over trials for each subject, normalized independently, and then averaged across subjects. To highlight the spatial differences learned by the model, four topographical visualizations are presented: overall relevance for correctly classified trials, correct versus wrong predictions, left-hand versus right-hand imagery, and feet versus hand imagery.

\begin{figure}[t]
    \centering
    \includegraphics[width=0.7\linewidth]{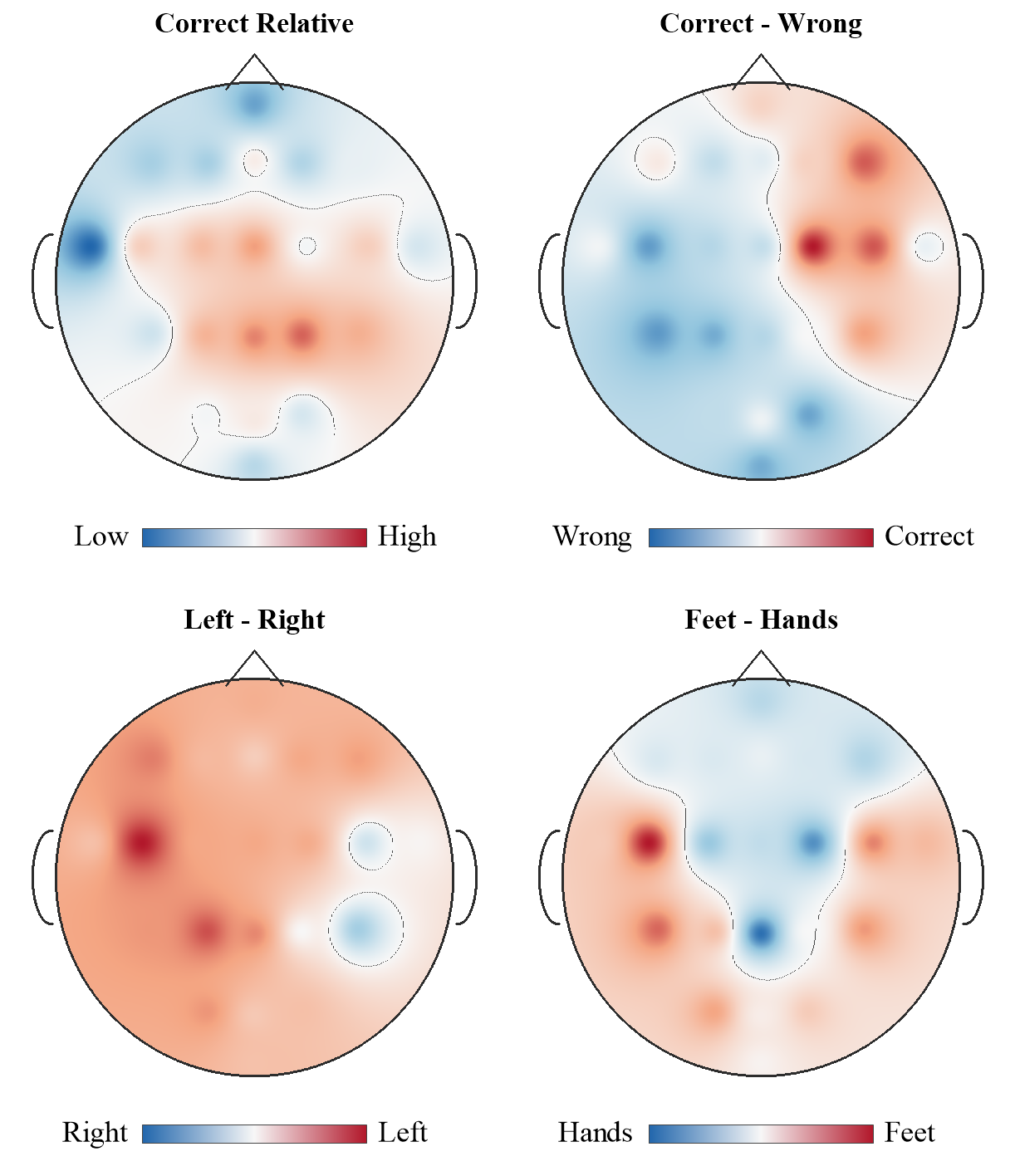}
    \caption{Grad$\times$Input channel relevance maps of LCRNet on the BCIC-IV-2a dataset. Red and blue indicate relatively stronger relevance for the first and second terms in each contrast, respectively.}
    \label{brain_region_analysis}
\end{figure}

As shown in Fig.~\ref{brain_region_analysis}, the relevance map of correctly classified trials exhibits stronger responses over the central and centro-parietal regions, which are closely associated with sensorimotor processing in motor imagery tasks. This observation is consistent with the neurophysiological characteristics of MI and suggests that the learned representations are mainly driven by task-relevant EEG activity.

The contrast between correct and wrong predictions reveals noticeably different spatial patterns. Correctly classified trials present more concentrated relevance over the sensorimotor area, whereas misclassified trials show weaker and more diffuse responses. This difference indicates that successful decoding is associated with more discriminative spatial evidence.

The class-wise contrasts further demonstrate that LCRNet learns distinct spatial representations for different motor imagery categories. In the left-versus-right comparison, the relevance maps exhibit clear lateralized patterns, reflecting the asymmetric cortical responses elicited by unilateral motor imagery. In contrast, the feet-versus-hands comparison highlights different activation patterns around the central region, which agrees with the different cortical representations of lower- and upper-limb movements.

Although Grad$\times$Input reflects model attribution rather than direct cortical activation, the resulting topographies are consistent with established neurophysiological knowledge of motor imagery. These observations suggest that the localized covariance representation and geometry-aware class modeling enable LCRNet to capture meaningful spatial relationships while preserving class-specific discriminative patterns.

\subsubsection{Spatial-Frequency Analysis for SSVEP}

\begin{figure}[t]
    \centering
    \includegraphics[width=0.95\linewidth]{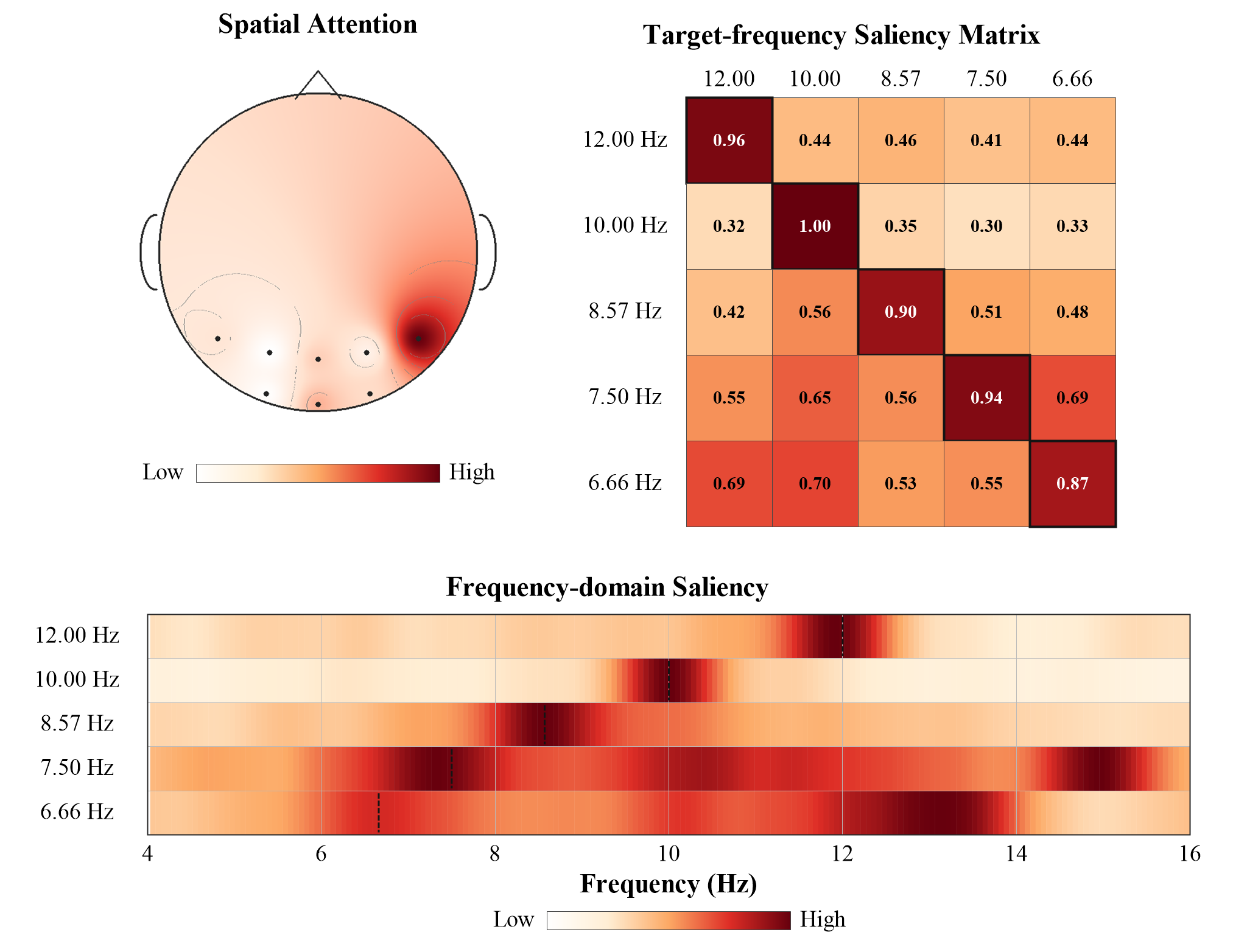}
    \caption{Spatial-frequency visualization of LCRNet on the MAMEM-SSVEP-II dataset. The spatial attention map highlights posterior visual regions. The frequency-domain saliency map and the target-frequency saliency matrix illustrate the frequency-selective responses learned for different stimulation frequencies.}
    \label{fig:ssvep_visualization}
\end{figure}

We further analyze the learned spatial and frequency representations of
LCRNet on the MAMEM-SSVEP-II dataset. Unlike MI decoding, which mainly
relies on discriminative spatial patterns over the sensorimotor cortex,
SSVEP decoding is characterized by stimulus-frequency-dependent oscillatory
responses originating from the visual cortex.
As shown in Fig.~\ref{fig:ssvep_visualization}, the spatial attention map
assigns the highest relevance to the posterior occipital region, which is
consistent with the visual cortical origin of SSVEP signals. The model
assigns larger weights to the occipital region than to other EEG channels.
The frequency-domain saliency map shows enhanced responses around the
target stimulation frequency for all SSVEP classes, although several
classes also exhibit secondary responses at neighboring frequencies. The
same pattern can also be observed in the target-frequency saliency matrix,
where the diagonal entries remain consistently larger than the
off-diagonal entries. These results indicate that the learned
representations retain frequency-selective characteristics and effectively
distinguish different stimulation frequencies.

The visualization results on both MI and SSVEP datasets show that LCRNet
captures different discriminative characteristics for the two EEG
paradigms. While MI decoding mainly relies on spatial patterns over the
sensorimotor cortex, SSVEP decoding emphasizes frequency-selective
responses in posterior visual regions. These results demonstrate that the
same LCRNet architecture can effectively handle both MI and SSVEP decoding
without task-specific modifications.

\subsubsection{Feature Distribution Visualization}

\begin{figure}[t]
    \centering
    \includegraphics[width=\linewidth]{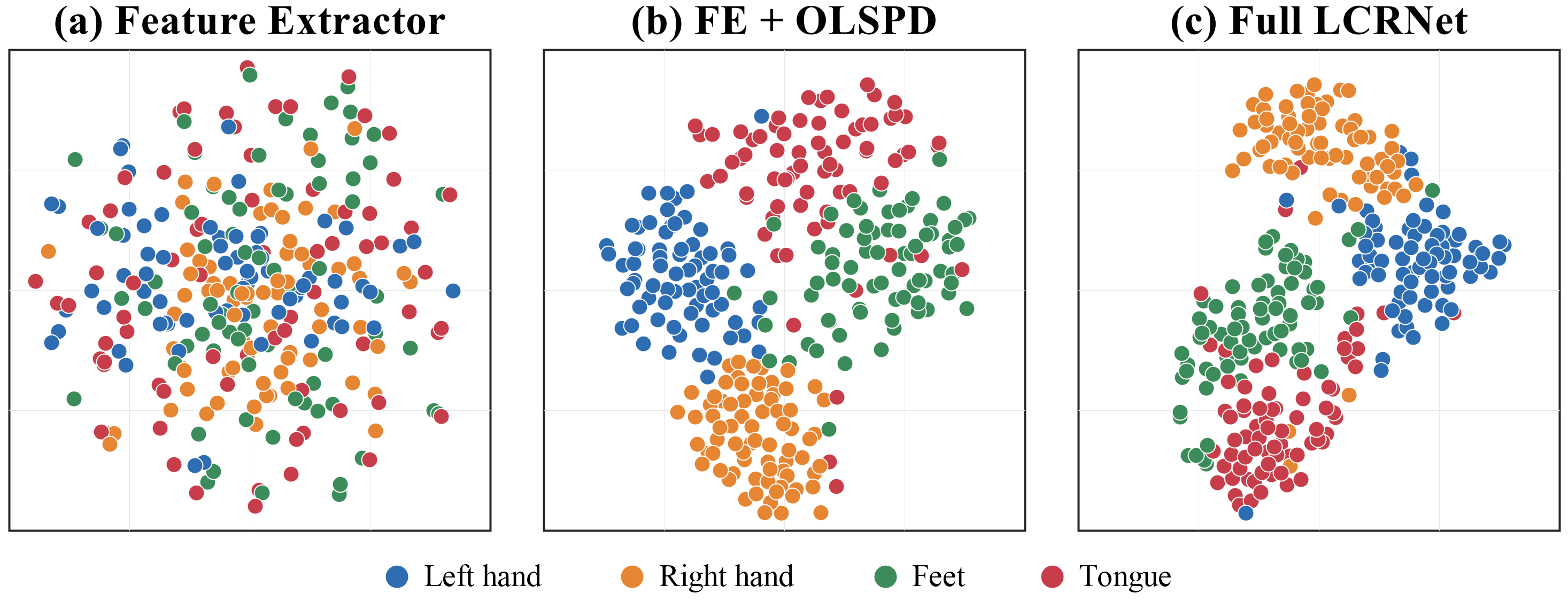}
    \caption{
    t-SNE visualization of feature distributions for subject 3 from the BCI-IV-2a dataset.
    (a) Feature extractor output.
    (b) Log-Euclidean representations after overlapping local SPD construction.
    (c) Final prototype-aware representations learned by LCRNet.
    Different colors represent different motor imagery classes.
    }
    \label{fig:tsne_visualization}
\end{figure}

We also visualize the feature distributions of subject 3 from the
BCI-IV-2a dataset using t-SNE to illustrate how LCRNet progressively
refines EEG representations, as shown in
Fig.~\ref{fig:tsne_visualization}. The visualization includes three stages
corresponding to the major components of LCRNet: the feature extractor,
overlapping local SPD construction, and the final prototype-aware
classifier.

As shown in Fig.~\ref{fig:tsne_visualization}(a), the features extracted by
the feature extractor still show substantial overlap among different
classes, indicating limited class discrimination. After overlapping local
SPD construction, samples from different classes form clearer clusters,
although partial overlap remains between several classes, as shown in
Fig.~\ref{fig:tsne_visualization}(b). These results show that localized
covariance modeling produces more discriminative feature representations.
Fig.~\ref{fig:tsne_visualization}(c) shows the final feature
representation produced by LCRNet. Compared with the previous two stages,
samples from the same class become more compact, while different classes
are more clearly separated. The geometry-aware class modeling module
further refines the localized SPD representations by modeling their
relationships with class prototypes, leading to more compact within-class
distributions and clearer separation between different classes. 
These observations are consistent with the quantitative results and further demonstrate the effectiveness of the
proposed LCRNet.

\section{Conclusion}

In this paper, we proposed LCRNet, a geometry-aware EEG decoding framework based on localized covariance representation learning. By constructing overlapping local SPD representations and performing class-wise prototype learning in the Log-Euclidean space, LCRNet effectively captures localized covariance representations and heterogeneous class distributions. A reliability-aware aggregation strategy further integrates patch-level geometric information for robust classification.
Experiments on two public MI datasets and one SSVEP dataset demonstrate the effectiveness and generalizability of the proposed framework. LCRNet consistently achieves competitive or superior performance compared with representative state-of-the-art methods, while the ablation study confirms the individual contributions of overlapping local SPD construction, geometry-aware prototype learning, and reliability-aware aggregation. The same architecture can be directly applied to different EEG paradigms without task-specific modifications, suggesting that localized covariance representation learning provides a unified and effective geometric framework for EEG decoding.
Future work will investigate higher-order structural modeling beyond
pairwise covariance dependencies to capture richer interactions among EEG
representations~\cite{lin2025high}.

\begin{acks}
This work was supported by JSPS KAKENHI Grant Numbers JP23H03507 and JP23K02469, and JST SPRING, Grant Number JPMJSP2136.
\end{acks}

\bibliographystyle{ACM-Reference-Format}
\bibliography{sample-base}

\appendix

\section{Appendix}
\label{Appendix}

For completeness and to facilitate future comparisons, the per-subject classification accuracies on the three public datasets are reported below.

\noindent\textbf{Table A1.} Per-subject classification accuracy (\%) on the BCIC-IV-2a dataset.

\begin{center}
\small
\renewcommand{\arraystretch}{1.15}
\resizebox{\columnwidth}{!}{
\begin{tabular}{lccccccccc}
\toprule
\textbf{Subject} & S1 & S2 & S3 & S4 & S5 & S6 & S7 & S8 & S9 \\
\midrule
\textbf{Accuracy} &
86.81 & 63.54 & 92.01 & 71.88 & 64.93 & 53.82 & 89.58 & 84.03 & 81.25 \\
\bottomrule
\end{tabular}
}
\end{center}

\noindent\textbf{Table A2.} Per-subject classification accuracy (\%) on the MAMEM-SSVEP-II dataset.

\begin{center}
\small
\renewcommand{\arraystretch}{1.15}
\resizebox{\columnwidth}{!}{
\begin{tabular}{lccccccccccc}
\toprule
\textbf{Subject} & S1 & S2 & S3 & S4 & S5 & S6 & S7 & S8 & S9 & S10 & S11 \\
\midrule
\textbf{Accuracy} &
83.0 & 87.0 & 78.0 & 26.0 & 35.0 &
81.0 & 71.0 & 24.0 & 90.0 & 67.0 & 95.0 \\
\bottomrule
\end{tabular}
}
\end{center}

\noindent\textbf{Table A3.} Per-subject classification accuracy (\%) on the OpenBMI dataset.

\begin{center}
\small
\renewcommand{\arraystretch}{1.15}
\resizebox{\columnwidth}{!}{
\begin{tabular}{cccccccccc}
\toprule
\textbf{Subject} & S1 & S2 & S3 & S4 & S5 & S6 & S7 & S8 & S9 \\
\midrule
\textbf{Accuracy} &
77.0 & 74.5 & 98.5 & 58.0 & 88.5 & 75.0 & 71.0 & 73.0 & 80.0 \\
\midrule

\textbf{Subject} & S10 & S11 & S12 & S13 & S14 & S15 & S16 & S17 & S18 \\
\midrule
\textbf{Accuracy} &
69.0 & 50.0 & 66.0 & 49.0 & 56.0 & 50.0 & 67.5 & 53.5 & 94.0 \\
\midrule

\textbf{Subject} & S19 & S20 & S21 & S22 & S23 & S24 & S25 & S26 & S27 \\
\midrule
\textbf{Accuracy} &
79.5 & 66.0 & 100.0 & 63.5 & 63.5 & 51.5 & 51.5 & 64.5 & 54.5 \\
\midrule

\textbf{Subject} & S28 & S29 & S30 & S31 & S32 & S33 & S34 & S35 & S36 \\
\midrule
\textbf{Accuracy} &
99.5 & 97.0 & 64.5 & 58.0 & 77.5 & 99.5 & 55.5 & 80.5 & 98.0 \\
\midrule

\textbf{Subject} & S37 & S38 & S39 & S40 & S41 & S42 & S43 & S44 & S45 \\
\midrule
\textbf{Accuracy} &
97.0 & 52.5 & 83.0 & 57.5 & 60.5 & 62.5 & 78.0 & 96.5 & 94.5 \\
\midrule

\textbf{Subject} & S46 & S47 & S48 & S49 & S50 & S51 & S52 & S53 & S54 \\
\midrule
\textbf{Accuracy} &
74.5 & 50.0 & 53.0 & 54.5 & 58.0 & 52.5 & 87.0 & 60.5 & 52.0 \\
\bottomrule
\end{tabular}
}
\end{center}

\end{document}